%% file: main.tex
\ifdefined\pdftexversion\pdfoutput=1\fi

\documentclass{article}

\usepackage{arxiv}                 

\usepackage{amsmath,amssymb,amsthm}
\usepackage{booktabs}
\usepackage{multirow}
\usepackage{threeparttable}
\usepackage{graphicx}
\usepackage{xcolor}
\usepackage{rotating}              
\usepackage{adjustbox}
\usepackage{microtype}
\usepackage{placeins}             
\usepackage{wrapfig}              
\usepackage[T1]{fontenc}

\usepackage[most]{tcolorbox}
\usepackage{fontawesome5}

\usepackage[numbers,sort&compress]{natbib}
\usepackage[bookmarks=true]{hyperref}
\hypersetup{
  colorlinks=true,
  linkcolor=blue!55!black,
  citecolor=blue!55!black,
  urlcolor=blue!55!black,
  pdfauthor={Xiangyu Shi, Putong Kang, Danish Tiro Galebotswe, Zahra Sadeghi, Guanzhong Hu, Yi-Ping Chen, Wei Chen, Jian Cao, Ping Guo, Qi Zhu},
  pdftitle={RoboTisan: Robotic English-Wheel Forming with Vision-Language Planning and Online Adaptation}
}

\graphicspath{{./}}
\newcommand{\arxivinput}[1]{\IfFileExists{arxiv/#1.tex}{\input{arxiv/#1}}{\input{#1}}}

\renewcommand{\shorttitle}{\sys{}: Robotic English-Wheel Forming with Vision-Language Planning and Online Adaptation}
\renewcommand{\headeright}{}
\renewcommand{\undertitle}{}

\definecolor{abstractboxfill}{HTML}{EAF3FB}
\definecolor{abstractboxline}{HTML}{A9CDE8}
\definecolor{abstractboxhead}{HTML}{1F6FAD}
\newtcolorbox{abstractbox}{
  enhanced,
  colback=abstractboxfill,
  colframe=abstractboxline,
  boxrule=0.6pt, arc=2pt,
  left=12pt, right=12pt, top=9pt, bottom=9pt,
  before skip=6pt, after skip=12pt,
}
\renewenvironment{abstract}
  {\begin{abstractbox}%
     \centerline{\color{abstractboxhead}\large\bfseries Abstract}\par\vspace{5pt}\small\noindent}
  {\end{abstractbox}}
\newcommand{\aboxlink}[2]{\par\smallskip\noindent\textcolor{abstractboxhead}{#1}\ \textbf{#2}}

\newcommand{\sys}{RoboTisan}
\newcommand{\ahat}{\hat a}
\newcommand{\aover}{a_{\mathrm{over}}}

\title{\sys{}: Robotic English-Wheel Forming with\\Vision-Language Planning and Online Adaptation}

\author{%
  Xiangyu Shi\thanks{Corresponding author. \texttt{xiangyushi2029@u.northwestern.edu}},
  Putong Kang, Danish Tiro Galebotswe, Zahra Sadeghi, Guanzhong Hu, \\[1pt]
  \bfseries Yi-Ping Chen, Wei Chen, Jian Cao, Ping Guo, Qi Zhu \\[4pt]
  {\normalfont\small Northwestern University}
}

\date{}

\begin{document}
\maketitle

\begin{abstract}
Artisan-type manufacturing is flexible but depends on skilled
operators, which limits its throughput and repeatability.
Automating it with a robot raises two challenges: solving a
complex inverse problem to plan where to apply the tool, and
adapting to physical uncertainty when errors cannot be undone.
To address these challenges, we present \sys{}, a closed-loop
robotic system for English-wheel forming, a representative
artisan-type task in which repeated rolling passes transform
flat sheet metal into curved panels.
Our hypothesis is that a planner trained in simulation can
decide the rolling regions and directions (i.e., where to form)
for a real sheet, while the amount of rolling (i.e., how much
to form) must be adapted to each sheet during real operation.
\sys{} therefore plans where to form with a vision-language
model fine-tuned on forming-simulator data. It decides how much
to form through online multi-pass adaptation, which bridges the
sim-to-real gap by estimating each sheet's response from scans
and adjusting the remaining passes under an overforming-risk
limit.
Across 225 simulated runs on 75 held-out targets with varying
sheet response, \sys{} increases successes from
56 to 88 and reduces overformed outcomes from 147 to 24
relative to the strongest open-loop baseline.
In preliminary physical trials, it keeps a single-ridge sheet
within tolerance and autonomously switches rolling regions for
a two-bump sheet. On an uncalibrated aluminium sheet, it stops
early and leaves the sheet underformed rather than overformed.
%
\aboxlink{\faGlobe}{Website:} \url{https://jasonshiii.github.io/RoboTisan/}
\aboxlink{\faEnvelope}{Contact:} \texttt{xiangyushi2029@u.northwestern.edu}
\end{abstract}


\input{arxiv/sections/01_intro}
\input{arxiv/sections/02_related}
\input{arxiv/sections/03_problem}
\input{arxiv/sections/04_planner}
\input{arxiv/sections/05_dose}
\input{arxiv/sections/06_evaluation}
\FloatBarrier
\input{arxiv/sections/07_discussion}

\bibliographystyle{plainnat}
\bibliography{refs}            

\end{document}

%% file: sections/01_intro.tex
\section{Introduction}

\begin{wrapfigure}{r}{0.27\textwidth}
  \vspace{-10pt}
  \centering
  \includegraphics[width=0.27\textwidth]{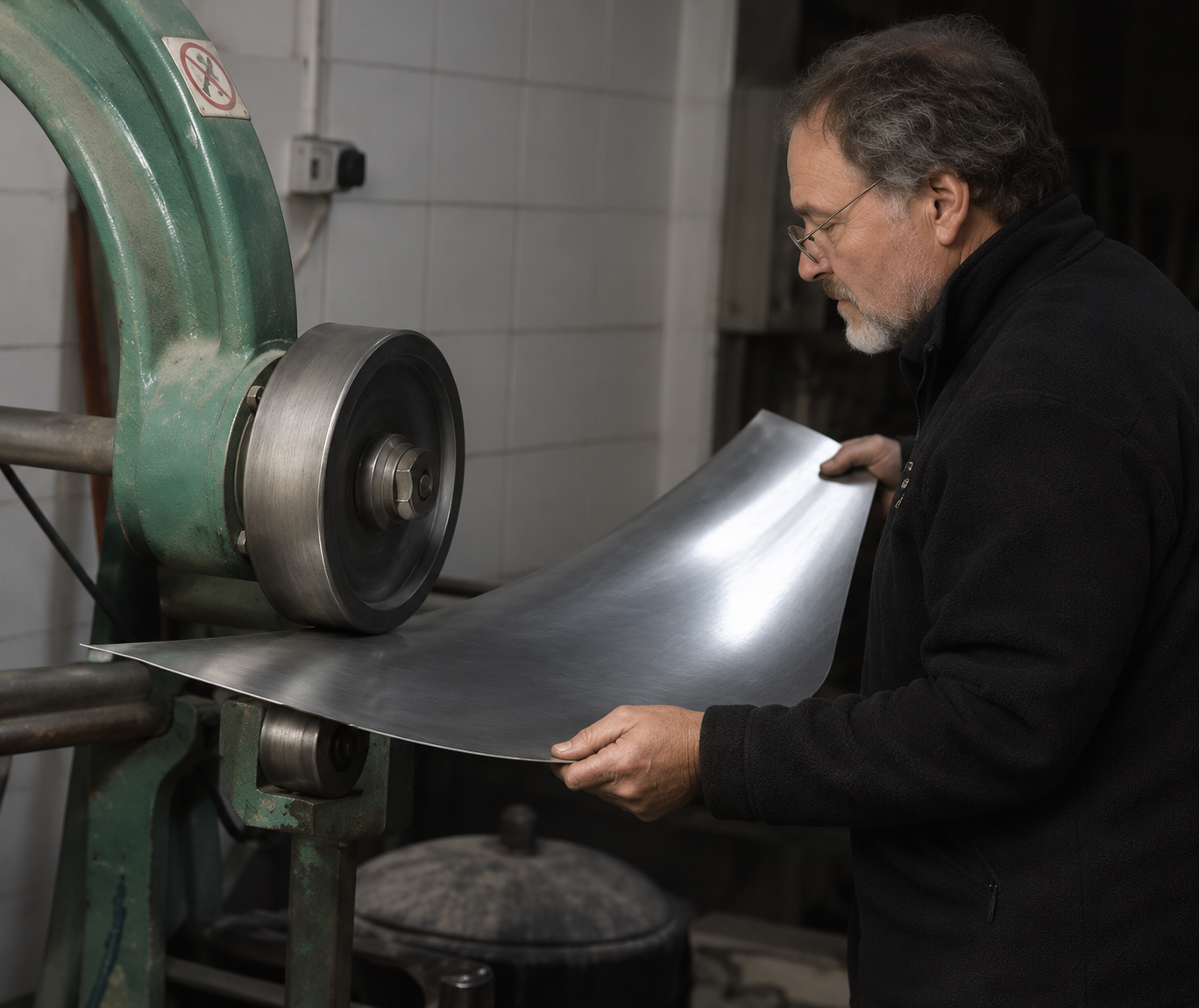}
  \caption{An artisan rolls a sheet between the wheels of an English wheel~\cite{moss_englishwheel_demo}.}
  \label{fig:artisan}
  \vspace{-8pt}
\end{wrapfigure}
Artisan-type manufacturing relies on skilled operators who
shape a workpiece step by step, observing it and adjusting how
they apply a general-purpose tool~\cite{breque2021industry,fan2025embodied}.
Such work is flexible because it needs no part-specific tooling,
but its throughput and repeatability are limited by the
operator's skill. English-wheel forming is a representative
example. An artisan rolls a flat sheet between a flat upper
wheel and a curved lower wheel (a crowned anvil) in repeated
\emph{passes} to make a curved panel without a die
(Figure~\ref{fig:artisan}). The
process is widely used for curved automotive and aerospace
panels~\cite{durkin2026preliminary}, but artisans spend years
learning it and panel accuracy depends on the
operator~\cite{huang2023robot,suarez2024feasibility}.

We aim to develop a robotic system that can perform such
artisan work, which raises two main challenges.
First, \textbf{the robot must solve a complex inverse problem} to plan
its toolpath. Deformation depends on sheet properties, loading
and prior passes, and different toolpaths can produce similar
shapes in very different execution times. Even an accurate
forward model therefore leaves the problem of selecting an
efficient toolpath~\cite{liu2025generalisable}. Second, \textbf{the
robot must adapt to physical uncertainty}. A real sheet may
deform differently from the model, overforming is irreversible,
and every shape scan interrupts rolling and adds time. The
robot must thus decide the rolling regions and directions
(i.e., \emph{where to form}), and the amount of rolling in
each region before the next scan (i.e., \emph{how much to
form}).

\begin{figure*}[t]
  \centering
  \includegraphics[width=\textwidth]{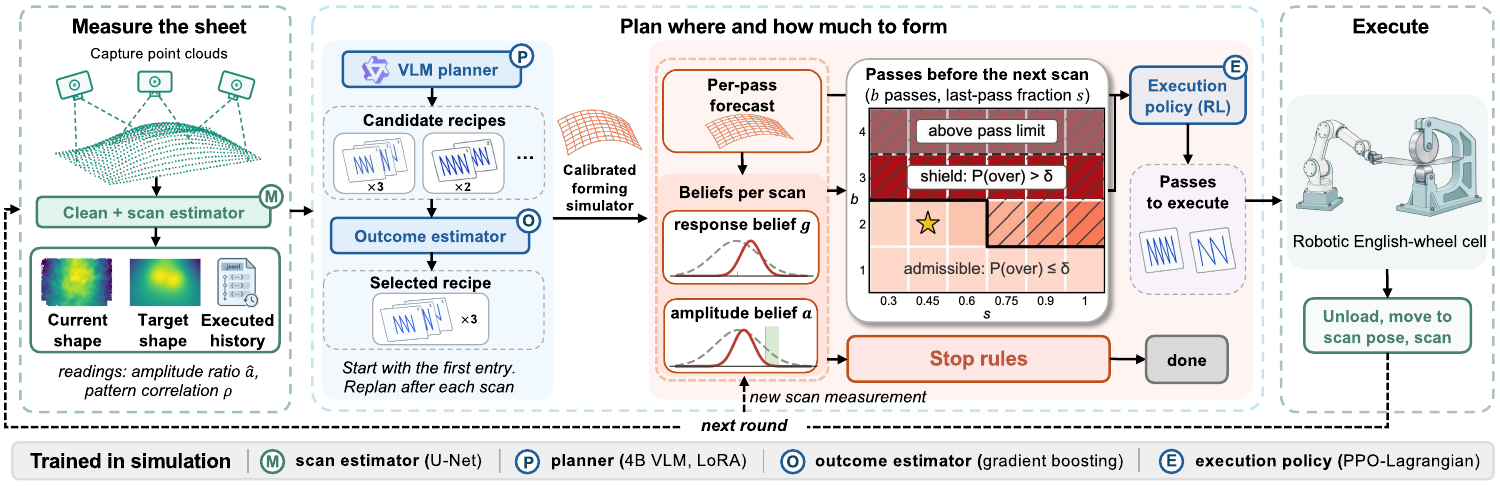}
  \caption{\textbf{\sys{} overview.} In each round, \sys{} measures the sheet, plans where to form (VLM planner and outcome estimator), decides how much to form through online multi-pass adaptation (beliefs, shield and RL execution policy), and executes the selected passes before the next scan. The four learned modules (M, P, O, E) are trained in simulation.}
  \label{fig:system}
\end{figure*}

Prior work has addressed parts of these challenges.
Feedback control has improved geometric accuracy in
incremental sheet forming through model predictive control
(MPC)~\cite{lu2016model}, layer-to-layer toolpath optimisation~\cite{fischer2023layer}, and learning-based MPC
with online adaptation~\cite{wang2023learning}.
However, model
inaccuracies can still cause substantial local shape
errors~\cite{fischer2023layer}, and repeatedly simulating
candidate toolpaths can make online
optimisation costly~\cite{chen2025adaptive}.
For robotic English-wheel forming,
Chen et al.~\cite{chen2025adaptive} combine a learned
Koopman model, MPC and online updates to control a strip's
planar midline profile. Our task additionally requires
selecting rolling regions and orientations across a full sheet and deciding when to scan.
Moreover, foundation models have been explored for
manufacturability-aware design and manufacturing process
planning~\cite{smartsheetsmith,DFM}, and recent vision-language models (VLMs) can infer robot action
locations from visual observations~\cite{bartsch2024llmcraft,pmlr-v270-yuan25c}.
Section~\ref{sec:related} surveys this work in more detail.

Our approach builds on the hypothesis that \textbf{a planner
trained in simulation can decide where to form on a real sheet,
but how much to form must be adapted to each sheet during
real operation}. This is because how strongly a sheet deforms per pass, which
we call its \emph{response}, varies with sheet properties and
loading. We therefore split the
problem into \emph{spatial planning} and \emph{online
multi-pass adaptation}, and develop \sys{}
(Figure~\ref{fig:system}), a fully automated, closed-loop
English-wheel forming system that integrates a six-axis robot
and three depth cameras.

For spatial planning, we fine-tune a VLM on trajectories from
a forming simulator calibrated against physical trials. From
the measured shape, the target shape and the rolling history,
the VLM proposes candidate \emph{recipes} (rolling regions,
directions, line counts and pass counts). An outcome
estimator then selects among them. For online multi-pass
adaptation, \sys{} combines several techniques to bridge the
sim-to-real gap~\cite{kumar2021rma,yu2017preparing}. A learned
scan estimator reconstructs the sheet shape from noisy
measurements. After each scan, \sys{} updates its estimates of
the sheet's shape and response and rules out actions with a
high predicted overforming risk. A reinforcement learning (RL)
policy then chooses how many passes to execute before the next
scan.

In summary, we make the following contributions.
(1) We develop a VLM-based planner that decides where to form,
trained only on forming-simulator data.
(2) We design an online multi-pass adaptation method that
decides how much to form on each real sheet under a limit on
overforming risk.
(3) We build \sys{}, an integrated robotic English-wheel
forming system, and evaluate it in simulation and in physical
forming trials.

%% file: sections/02_related.tex
\section{Related Work}
\label{sec:related}

\paragraph{Robotic sheet forming with feedback.}
English wheeling and incremental sheet forming (ISF) both shape a sheet through repeated tool motion. ISF has been studied in conventional and robot-driven setups~\cite{jeswiet2005asymmetric,schafer2005incremental}, and Music and Allwood characterised how local tool motion deforms the sheet in both processes through spatial impulse responses~\cite{music2012spatial}. In robotic English wheeling, prior systems have executed recorded or simulated toolpaths~\cite{huang2023robot}, integrated gripping, force sensing and metrology~\cite{suarez2024feasibility}, and tracked sheet deformation during forming~\cite{zhang2024inprocess}. In ISF, feedback has been used to correct a planned path~\cite{allwood2009closedloop,lu2016model,lu2017twodirectional}, including layer-to-layer toolpath optimisation~\cite{fischer2023layer} and learning-based MPC with online adaptation~\cite{wang2023learning}, and regression models trained on scanned parts have adjusted toolpaths to compensate for geometric deviations~\cite{mollensiep2020regression}. For English wheeling, Chen et al.\ optimise toolpaths with a Koopman model and MPC, updating the model as measurements arrive~\cite{chen2025adaptive}. These controllers act on a profile or on a fixed toolpath parameterisation. \sys{} instead selects rolling regions and orientations across the whole sheet from height fields, and separately decides how many passes to execute between scans.

\paragraph{Forming simulation and calibration.}
Inherent-strain models prescribe local strain and compute the resulting shape through an elastic solve~\cite{murakawa2010concept,efrati2009elastic}. In peen forming, this approach predicts the deformation of a treatment pattern~\cite{faucheux2018simulating} and selects a pattern for a target shape~\cite{sushitskii2023determination}. Our simulator likewise represents each rolling pass by local in-plane growth~\cite{kang2025psm,vanrees2017growth}. Following work on calibrating simulators from physical trials~\cite{chebotar2019closing}, we fit its growth and hardening parameters to measured passes on our cell, and treat the remaining mismatch as a per-sheet response that is estimated online.

\paragraph{Foundation models for process planning.}
Language models select robot skills by feasibility~\cite{ahn2022saycan}, and vision-language-action models predict robot actions from visual observations and language instructions~\cite{brohan2023rt2,kim2024openvla}. Foundation models have also been applied to design automation and manufacturing process planning~\cite{shi2026step,smartsheetsmith,DFM}, and recent VLMs can infer where a tool should act from images~\cite{bartsch2024llmcraft,pmlr-v270-yuan25c}. Because such models can fail silently on physical tasks, their plans have been checked against formal safety specifications~\cite{zhan2026sentinel} or rehearsed in a physical sandbox before execution~\cite{yan2026rehearsebot}; we check each recipe with an outcome estimator and a shield instead. Rendering a non-image signal as an image also lets a pretrained vision model be reused without architectural changes~\cite{shi2026kaleido}; we likewise present height fields to the VLM as images. Our VLM outputs a forming recipe, i.e., working regions, rolling orientations, line counts and pass counts, which a deterministic interface translates into robot motions.

\paragraph{Candidate selection and feedback execution.}
Learned verifiers rank sampled solutions on reasoning tasks~\cite{cobbe2021training,lightman2024verify,snell2025scaling}. Our outcome estimator applies this idea to forming: it predicts the final amplitude of each candidate recipe, and the ranking penalises predicted overforming because excess deformation is irreversible. Deciding how much of the selected recipe to execute before measuring again also changes how informative the next scan is, which connects it to dual control~\cite{feldbaum1960dual,barshalom1974dual,mesbah2018stochastic}. We train this execution policy with PPO~\cite{schulman2017ppo} under a shield that removes high-risk actions~\cite{alshiekh2018safe}, following safe RL practice~\cite{ray2019benchmarking}. As in belief-based RL for partially observed control~\cite{zhan2026belief}, the policy conditions on belief statistics rather than on raw observations.

%% file: sections/03_problem.tex
\section{\sys{} Design}
\label{sec:design}

\sys{} repeats a measure-plan-execute loop (Figure~\ref{fig:system}).
In each round, it scans the sheet, plans where to form, decides
how much to form, and executes the selected passes. We first
set up the task and the system, and then present spatial
planning and online multi-pass adaptation. Implementation details are collected in Section~\ref{sec:impl}.

\subsection{Problem Setup and System Overview}
\label{sec:problem}

\subsubsection{Task Setup and Representation}
\begin{wrapfigure}{r}{0.42\textwidth}
  \vspace{-12pt}
  \centering
  \setlength{\tabcolsep}{2pt}
  \begin{tabular}{@{}cc@{}}
    \includegraphics[height=3.1cm]{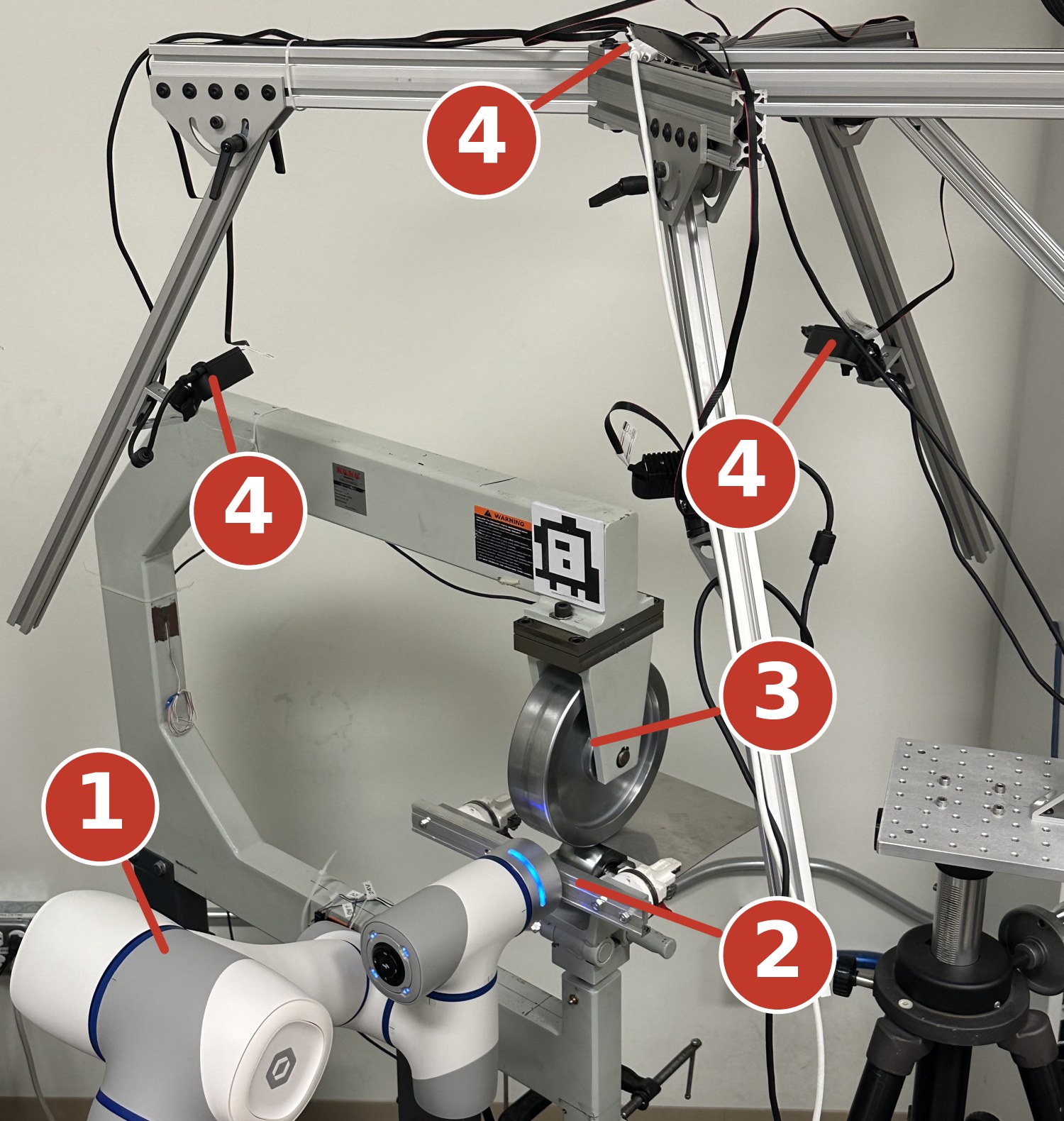} &
    \includegraphics[height=3.1cm]{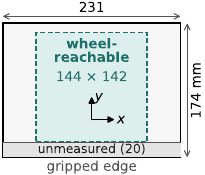} \\[-1pt]
    \footnotesize (a) & \footnotesize (b)
  \end{tabular}
  \caption{\textbf{The \sys{} cell.} (a) A robot arm (1) feeds the sheet (2) through the English wheel (3) under three depth cameras (4). (b) The sheet region that the wheel can reach (dimensions in mm).}
  \label{fig:cell}
  \vspace{-8pt}
\end{wrapfigure}
A six-axis arm grips a $231\times174\times1.0$\,mm sheet along one long edge and feeds it through the wheel
(Figure~\ref{fig:cell}a). The anvil is loaded to 250\,N before a pass and held. A \emph{recipe} is an ordered list of toolpath entries,
each specifying a rectangular working region (centre, size,
tilt; Figure~\ref{fig:cell}b), rolling orientation, line count $N$ and pass count.
In one \emph{pass}, the wheel rolls the $N$ lines of a region
along a zigzag path, like an artisan's back-and-forth rolling. Combinations across regions and orientations produce
varied shapes. We subtract each height field's best-fit plane to remove
sheet tilt. We measure progress toward target $T$ by the amplitude ratio $\ahat$, the measured-to-target ratio
of robust height spans (0.5th--99.5th percentiles), and the
pattern correlation $\rho$ between the two fields. In simulation, a run is
\emph{successful} if its final amplitude ratio is in $[0.93,1.07]$ and $\rho\ge0.99$, \emph{overformed} above 1.07,
\emph{underformed} below 0.93, and a \emph{pattern mismatch} otherwise.

\subsubsection{Forming Simulator}
We use a forming simulator based on a Kirchhoff--Love thin-shell model with a bilayer
representation~\cite{kang2025psm,vanrees2017growth}. Rolling introduces differential permanent in-plane strain between
the layers, which produces bending. We obtain the resulting shape by minimising elastic energy, and strain hardening
reduces the contribution of repeated passes. We calibrate
the simulator against measurements from a steel sheet scanned after each pass. It supplies the training data and, during
execution, predicts the deformation of upcoming passes. For each upcoming pass $j$, the simulator predicts an amplitude-ratio increment $\Delta_j$ at the calibrated response. We model the actual increment as $g\Delta_j$ with per-pass variation, where the \emph{response multiplier} $g$ ($g=1$ at the calibrated response) captures differences in sheet properties and loading and is estimated online.

\subsubsection{Measurement and the Learned Scan Estimator}
\label{sec:measure}
We merge point clouds from three depth cameras, crop them to the observed sheet region, and clean the resulting height field. Residual noise can still inflate its span: even a flat sheet yields an amplitude ratio of 0.16--0.44, which can cause premature stopping or incorrect overforming assessments. We therefore use a small U-Net, the \emph{scan estimator}, which restores the smooth sheet geometry from these corrupted observations. To reduce the gap between simulation and physical measurements, we train it on clean simulated fields paired with synthetic scans generated using a noise, dropout and registration-shift model fitted to real cell scans, which requires no labelled physical shapes. We compute $\ahat$ and $\rho$ from the restored field. On held-out pairs, the median ratio of estimated to true span improves from 1.12 to 0.97.

\begin{figure}[t]
  \centering
  \includegraphics[width=0.6\linewidth]{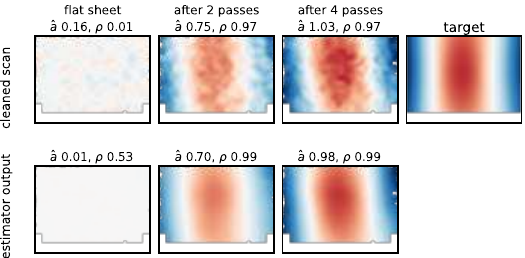}
  \caption{\textbf{Scan estimator on a recorded steel run.} Top: cleaned height fields of the flat sheet and after two and four passes, with the amplitude ratio $\ahat$ and pattern correlation $\rho$ computed from them; bottom: the scan estimator's output for the same scans; right: the target. The cleaned flat sheet already reads $\ahat=0.16$, the estimator 0.01.}
  \label{fig:scanest}
\end{figure}

On the same 1,184 pairs it reduces the RMS error to the clean field from 0.49 to 0.19\,mm, and on 2,166 scans from simulated closed-loop development runs it cuts false stops (readings at or above the 0.95 stopping level of Section~\ref{sec:dose} while the true amplitude is still below it) from 424 to 17. Figure~\ref{fig:scanest} shows its effect on a recorded physical run.

\subsubsection{Closed-Loop Execution and Block Selection}
After scan $k$, the system maintains the measured field $M_k$,
execution history $h_k$ and belief $B_k$ over deformation
response and noise-free amplitude. The planner selects a recipe
from $M_k$, target $T$ and $h_k$ (Section~\ref{sec:planner}).
Before rescanning, the robot executes passes from only the
first entry. It retains the entry's region and
orientation, and adjusts its line and pass counts through
online adaptation (Section~\ref{sec:dose}). The planner
replans the recipe after each scan.

Between scans, the robot executes a \emph{block} $(b,s)$: $b$ passes within one region without lifting the wheel, with the final pass using a fraction $s$ of the planned rolling lines. This provides finer control near the target, with a predicted increment of $s^\gamma$ times that of a full pass ($\gamma=0.76$, fitted in simulation).

%% file: sections/04_planner.tex
\subsection{Where to Form: Spatial Planning}
\label{sec:planner}

The planner generates a recipe from the current and target
shapes. Its line and pass counts are nominal amounts at the
calibrated response.
We fine-tune Qwen3-VL-4B-Instruct~\cite{bai2025qwen3vl} with low-rank adapters~\cite{hu2022lora} to generate toolpath recipes from simulated forming trajectories. We normalise the current and target height fields independently to highlight geometry, and supply their numerical height ranges as text to preserve absolute scale. The input also includes the executed history, which tells the planner about prior rolling and the associated strain hardening that the current shape alone does not reveal.

The dataset contains 480 trajectories across five categories: single ridges, cross ridges, tilted ridges, multi-region shapes, and multi-region shapes with independently tilted regions. We split trajectories within each category into training, development and test sets, containing 330, 75 and 75 trajectories in total, before extracting examples. Each example pairs an earlier height field with a later one from the same trajectory as the current and target shapes, and the intervening passes define the recipe label. We train the outcome estimator on recorded examples from the training and development splits, supplemented by simulated executions of planner-generated recipes on development states. We also use development data for surrogate fitting and all model and policy selection, including the risk limit $\delta$ (Section~\ref{sec:dose}). We reserve test trajectories for Section~\ref{sec:eval}.

\begin{figure*}[t]
  \centering
  \includegraphics[width=\textwidth]{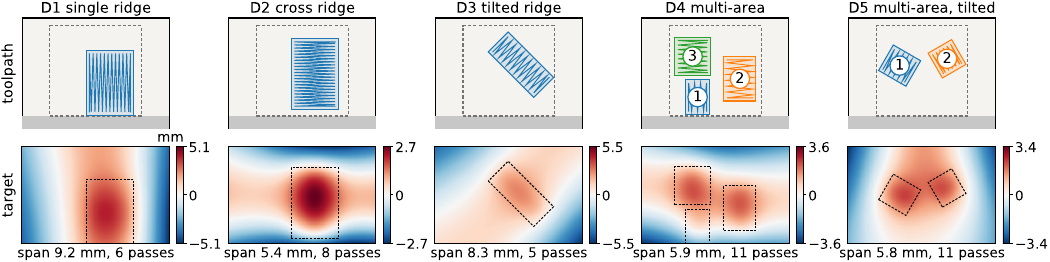}
  \caption{\textbf{Target categories.} Top: working regions and rolling lines of one example recipe per category, numbered in execution order; the dashed rectangle is the wheel-reachable region and the grey band the strip near the gripper that is excluded from measurement. Bottom: the corresponding target height fields after plane removal (colour bars in mm), with each target's span and pass count.}
  \label{fig:categories}
\end{figure*}

\paragraph{Target categories.} Figure~\ref{fig:categories} shows one example per category, labelled D1--D5. D1 contains single ridges from one untilted region rolled at orientation 0 (120 trajectories, 24 of them with smaller regions for localised bends); D2 single ridges rolled at orientation 90, i.e., across the feed direction (60); D3 ridges tilted by $\pm15^\circ$, $\pm30^\circ$ or $\pm45^\circ$ (80); D4 two to four non-overlapping untilted regions with mixed orientations (100); and D5 two or three regions, each with its own tilt (120). Single-region trajectories have two to eight passes and multi-region ones at most twelve, and targets spanning less than 5\,mm are excluded because a cleaned scan of a flat sheet already spans about 2\,mm.

To account for variation in the forming amounts proposed by the planner, we sample eight candidate recipes at each planning step. Evaluating all candidates with the full simulator would be costly: simulating four passes of one recipe takes approximately 100\,s. Instead, a gradient-boosted outcome estimator predicts each recipe's final amplitude in milliseconds from the current state, execution history and recipe features. We rank candidates by proximity to the target amplitude, with an additional penalty for predicted overforming. At the calibrated response, this selection increases open-loop successes from 36 to 50 out of 75 targets (Table~\ref{tab:main}). These predictions assume the calibrated response, which motivates the online adaptation in Section~\ref{sec:dose}.

%% file: sections/05_dose.tex
\subsection{How Much to Form: Online Multi-Pass Adaptation}
\label{sec:dose}

After each scan, \sys{} decides how much to form before the
next scan in three steps. First, it updates its beliefs about
the sheet's amplitude and response. Second, it removes
candidate blocks whose predicted overforming risk exceeds the
limit $\delta$. Third, an RL execution policy selects one of
the remaining blocks, trading progress against scan time.

\subsubsection{Amplitude and Response Beliefs}
The scan estimator's amplitude-ratio error is comparable to the allowed deviation of $\pm0.07$ from the target. We therefore maintain an \emph{amplitude belief} $\mathcal N(a_k,w_k)$ over the noise-free amplitude ratio on the scan estimator's scale, where $a_k$ is the estimated ratio and $w_k$ its variance. A block $(b,s)$ has predicted increment $D=\sum_{j=1}^{b-1}\Delta_j+s^\gamma\Delta_b$, giving a predicted mean $a_k+\bar gD$, where $\bar g=\mathbb E[g]$, and the variance in Eq.~(\ref{eq:risk}). Each scan updates this prediction by inverse-variance weighting.

The \emph{response belief} models $\log g$ as $\mathcal N(\mu_k,v_k)$, ensuring a positive response multiplier. The prior reflects the training range $[0.6,1.6]$, $\hat g=e^{\mu_k}$ is the point estimate, and $\bar g=\hat g e^{v_k/2}$ is the belief mean. After each block, the simulated and measured height-field changes over the same passes, $\Delta F$ and $\Delta M$, give a response observation
$r=\langle\Delta M,\Delta F\rangle/\langle\Delta F,\Delta F\rangle$.
We discard low-signal
observations and clip $r$ to a positive range before
updating the belief with $\log r$ by inverse-variance weighting. Larger predicted changes improve the signal relative to scan noise (a dual effect~\cite{mesbah2018stochastic}).

\subsubsection{Risk Screening and Stopping}
For a candidate block $(b,s)$ with predicted increment $D$, we approximate the post-block amplitude ratio as Gaussian, with linearised response variance and independent per-pass fluctuations. This gives the predicted overforming probability
\begin{equation}\label{eq:risk}
  p_k(b,s)\approx
  1-\Phi\!\left(
  \frac{\aover-(a_k+\bar g D)}
  {\sqrt{w_k+(\bar g D)^2
  (v_k+\sigma_{\mathrm p}^2/b+\sigma_{\mathrm{fc}}^2)}}
  \right),
\end{equation}
where $\Phi$ is the standard normal cumulative distribution function, and $\sigma_{\mathrm p}$ and $\sigma_{\mathrm{fc}}$ are relative per-pass and forecast-error standard deviations. The threshold $\aover=1.05$ maps the true upper limit of 1.07 to the scan estimator's scale, which reads approximately 0.98 of the true ratio on the calibration run.

After each scan, execution stops when the 16-pass budget
is exhausted, $a_k\ge0.95$, or no progress is made over
three replans. If execution continues, we simulate the selected recipe's first entry. The \emph{next-step risk test} stops execution if even one pass with the minimum feasible line count exceeds the risk limit $\delta$. The \emph{shield}~\cite{alshiekh2018safe} retains blocks with $p_k(b,s)\le\delta$, subject to the remaining budget, at most eight passes, and the response-adjusted limit $\lceil n_{\mathrm{plan}}/\hat g\rceil$, where $n_{\mathrm{plan}}$ is the entry's planned pass count.

When the smallest step's predicted height-span increase is
below the 0.3\,mm scan-noise floor, execution continues,
falling back to that step if no candidate satisfies the
risk limit. This is the only exception to the limit.

\subsubsection{RL Execution Policy and Baselines}
\label{sec:sched}

Among admissible blocks, a \emph{greedy policy} maximises expected progress
before the next scan, $a_k+\bar gD$. With the same predictions
and constraints, the RL execution policy optimises full-run return,
balancing final amplitude accuracy and execution time.
Its inputs include simulator predictions, both beliefs,
the scan-estimator reading, passes and scans used, and the
pass-to-scan time ratio. The shield and pass limit mask actions $(b,s)$ with
$b\in\{1,\dots,8\}$ and $s\in\{0.30,0.35,\dots,1.00\}$.

We initialise a two-layer policy by behaviour cloning of the greedy policy, and then train it with PPO~\cite{schulman2017ppo} and a Lagrangian penalty~\cite{ray2019benchmarking} in a scalar surrogate fitted to simulated rollouts. The surrogate avoids the cost of running the full simulator over many training episodes, and models amplitude evolution, response variability and measurement noise. The undiscounted return is
\begin{equation}
G = R_{\mathrm{term}}(a)
-\sum_k \frac{t_k}{600\,\mathrm{s}}
-\lambda\,\mathbf{1}[a>1.07].
\label{eq:reward}
\end{equation}
Here $a$ is the final noise-free amplitude ratio, $t_k$ is the
modelled block time, and the terminal reward is
\[
R_{\mathrm{term}}(a)=
\begin{cases}
1, & 0.93\le a\le1.07,\\
-2, & a>1.07,\\
-0.5+\ln(\max(a,0.05)), & a<0.93.
\end{cases}
\]
 We update the multiplier
$\lambda\ge0$ to target a training overforming
rate below $\delta=0.1$, complementing the shield's block-level
risk screening. We evaluate pattern correlation in the full
simulator but omit it from the scalar training objective.

We compare against the greedy policy, a \emph{threshold rule} and a \emph{fixed cadence} of two passes per scan. The threshold rule selects full passes below an amplitude cap and thins the final pass toward a target level, with three parameters selected by random search in the surrogate. All methods share beliefs, predictions, pass limits, the next-step risk test and stopping rules. Only the greedy policy and the RL execution policy use the shield.

\subsection{Implementation Details}
\label{sec:impl}

\paragraph{Measurement.} Each capture is gridded at 2\,mm, cleaned of outliers and dropouts and smoothed, which reduces a flat sheet's robust span from 4.6 to 2.3\,mm; repeated scans of an unchanged sheet scatter by 0.01--0.03 in $\ahat$. The scan estimator's training scans degrade simulated fields with spatially correlated noise, outlier clusters, glare dropouts, ragged edges, a per-camera bias ramp and waviness, each fitted to scans of the steel sheet used for simulator calibration, followed by the same cleaning.

\paragraph{Planner.} A fixed system prompt defines the sheet frame, the reachable region, the input and output format and seven sentences of process knowledge; each request adds the current and target images, their height ranges and the executed history (Figure~\ref{fig:prompt}). The planner answers with one JSON object listing, in execution order, each entry's working region (centre, size, tilt), rolling orientation, line count and pass count. At most 30 state pairs per training trajectory, stratified over planning horizons, give 6,239 fine-tuning examples (2,112 from flat sheets), whose current fields are degraded with the scan noise model and cleaned as during execution. We fine-tune LoRA adapters ($r=\alpha=16$, 39.3M parameters) on both the vision and the language tower for three epochs at learning rate $2\times10^{-4}$. The full system samples eight candidates at temperature 0.7 in one generation call (median 15\,s on one GPU) and executes the outcome estimator's pick; the single-recipe configuration decodes one recipe greedily (median 12\,s). The open-loop evaluations of Sections~\ref{sec:eval:frontier} and~\ref{sec:eval:planner} give our planner a single attempt per task.

\begin{figure}[t]
  \footnotesize
  \hrule\vspace{2pt}
\begin{verbatim}
SYSTEM (fixed text)
  Role and sheet frame: 231 x 174 x 1.0 mm sheet, gripped along y = -87 mm; origin at
  the sheet centre, x across the feed, y along it, z above the best-fit plane; strip
  below y = -67 mm hidden by the gripper; reachable rectangle x in [-72.1, 72.1] mm,
  y in [-67, 75] mm, inside which every working area must lie.
  INPUTS: Image 1 = CURRENT height field, Image 2 = TARGET (colours scaled per image,
  white = no data); HISTORY = executed actions (working area, zigzag, passes done).
  PROCESS FACTS: seven sentences (forming only adds deformation; the strips set the
  curvature direction; strip width and spacing; more and longer strips add more
  deformation; work hardening of 0.80 per repeated pass; one working area curls the
  whole sheet; heights are relative to the best-fit plane).
  TASK: predict the remaining actions; answer with ONLY
  {"plan": [{"wa": {"center_xy": [x, y], "size_wh": [w, h], "angle": int},
             "zigzag": {"rot": 0 or 90, "N": int}, "hits": int}, ...]}
REQUEST (per call, with the two images)
  Image 1 (CURRENT) z range = [-1.11, 0.98] mm. Image 2 (TARGET) z range = [-3.8, 2.68] mm.
  HISTORY: (empty - the sheet is untouched)
ANSWER (recorded label of this test sample, a tilted ridge from the flat sheet)
  {"plan": [{"wa": {"center_xy": [-17.8, 6.2], "size_wh": [59.0, 74.8], "angle": -45},
             "zigzag": {"rot": 0, "N": 16}, "hits": 6}]}
\end{verbatim}
  \vspace{1pt}\hrule
  \caption{\textbf{Structure of one planner request.} The fixed system text (abridged here; the process facts are summarised), the per-request text that accompanies the two images, and the recorded answer. The planner is fine-tuned on system and request text in one message; the closed-source models receive the system text once and, for $k$-shot prompting, $k$ training requests with their answers as earlier turns.}
  \label{fig:prompt}
\end{figure}

\paragraph{Outcome estimator.} Its inputs are the measured span of the current field, a summary of the executed history and per-entry recipe features (geometry, line and pass counts, pitch, area, and a hardening-weighted line count that discounts lines rolled repeatedly); the target is not an input. It is trained on 7,842 recorded state--recipe pairs from the training and development trajectories plus 584 simulated planner-generated recipes on development states, as five gradient-boosted regression-tree models~\cite{friedman2001greedy} averaged in log space. With $a_{\mathrm{pred}}$ the predicted final ratio, the selected recipe minimises $|a_{\mathrm{pred}}-0.98|+3\max(0,a_{\mathrm{pred}}-1.03)$, which favours a final amplitude slightly below the target and penalises predicted overforming. On flat-start test examples, its median error in the final amplitude is 3.1\%, and its predicted amplitude class (below, within or above the tolerance) is correct for 76\%.

\paragraph{Beliefs.} The response observation enters as $y=\log r$ with variance $v_y=(\sigma_r/(d\,r))^2+\sigma_{\mathrm p}^2/b$, where $d$ is the block's predicted height-span increase, $\sigma_r=0.76$\,mm a scan-noise constant fitted on simulated closed-loop runs, $\sigma_{\mathrm p}=0.03$ the relative per-pass fluctuation and $b$ the block's pass count; the belief is updated as $v_{k+1}=(1/v_k+1/v_y)^{-1}$, $\mu_{k+1}=v_{k+1}(\mu_k/v_k+y/v_y)$, and no observation is taken when $d$ is below 0.3\,mm. The prior has a standard deviation of 0.28 in $\log g$; the amplitude belief starts at 0 with a standard deviation of 0.02, and its forecast-error term is $\sigma_{\mathrm{fc}}=0.23$, fitted on simulated closed-loop traces. Because the first block's $r$ falls systematically below $g$ in simulation, which we attribute to geometric stiffening of the curved shell and the scan estimator's slight span shrinkage, the response update divides the first block's $r$ by an attenuation factor between 0.90 and 0.99 fitted on development runs.

\paragraph{Consistency check.} All execution policies run through one decision function; replayed against every recorded simulation run and the recorded physical runs, it reproduces each recorded decision.

%% file: sections/06_evaluation.tex
\section{Evaluation}
\label{sec:eval}

\begin{table*}[t]
  \caption{Number of simulated runs with each outcome on the 75 test targets at each response multiplier $g$, with risk limit $\delta=0.1$ (bold: best closed-loop method).}
  \label{tab:main}
  \centering\scriptsize
  \begin{threeparttable}
  \setlength{\tabcolsep}{2.5pt}
  \begin{adjustbox}{width=\textwidth}
  \begin{tabular}{@{}llrrrrrrrrrrrrrr@{}}
    \toprule
    & & \multicolumn{4}{c}{$g=1.0$} & \multicolumn{4}{c}{$g=1.2$} & \multicolumn{4}{c}{$g=1.4$} & Decision time & Time/ \\
    \cmidrule(lr){3-6}\cmidrule(lr){7-10}\cmidrule(lr){11-14}
    Execution & Method & Succ. & Over & Under & Patt. & Succ. & Over & Under & Patt. & Succ. & Over & Under & Patt. & per round (s) & success (s) \\
    \midrule
    \multirow{3}{*}{Open loop} & Our planner, single recipe & 36 & 12 & 21 & 5 & 12 & 58 & 1 & 3 & 0 & 74 & 0 & 0 & 12 & 915 \\
    & Our planner + outcome est. & 50 & 6 & 15 & 4 & 6 & 66 & 0 & 3 & 0 & 75 & 0 & 0 & 15 & 810 \\
    & GPT-6 Astra, 20-shot & 37 & 9 & 18 & 11 & 7 & 62 & 1 & 5 & 0 & 75 & 0 & 0 & 148 & 1580 \\
    \midrule
    \multirow{4}{*}{Closed loop} & Fixed cadence & 45 & 7 & 10 & 13 & 19 & 28 & 16 & 12 & 13 & 43 & 8 & 11 & \multirow{4}{*}{48} & 1812 \\
    & Threshold rule & 44 & 3 & 18 & 10 & 22 & 10 & 25 & 18 & 14 & 20 & 29 & 12 & & 1642 \\
    & Greedy policy$^\dagger$ & 41 & \textbf{1} & 21 & 12 & 23 & 10 & 27 & 15 & 14 & 18 & 28 & 15 & & 1742 \\
    & RL execution policy (ours)$^\dagger$ & \textbf{47} & \textbf{1} & 20 & 7 & \textbf{26} & \textbf{6} & 26 & 17 & \textbf{15} & \textbf{17} & 25 & 18 & & \textbf{1579} \\
    \bottomrule
  \end{tabular}
  \end{adjustbox}
  \begin{tablenotes}[flushleft]\footnotesize
    \item[] Succ., Over, Under, Patt.: successful, overformed, underformed, pattern mismatch (single recipe: 1 invalid recipe per $g$).
    $^\dagger$Shield (Section~\ref{sec:dose}); times: Section~\ref{sec:protocol}. All closed-loop methods use the same VLM planner and outcome estimator; rows differ in execution policy.
  \end{tablenotes}
  \end{threeparttable}
\end{table*}

\subsection{Simulation Setup}
\label{sec:protocol}

We evaluate each method on 75 held-out targets from flat sheets
at $g\in\{1.0,1.2,1.4\}$, yielding 225 runs per method.
The stronger responses reflect observed variation on the cell
and stress-test resistance to overforming. We simulate response mismatch by scaling each pass's introduced strain by $g$.
Synthetic scans provide observations
(Section~\ref{sec:measure}), and we score outcomes on noise-free
final fields.

We generate open-loop recipes at the calibrated response and execute them unchanged at each $g$. Among GPT-6 Astra, Gemini 4 Argon and Claude Fable 5.1 with 0, 5 and 20 in-context examples, GPT-6 Astra with 20 examples achieves the highest success rate and serves as the frontier-model baseline (Section~\ref{sec:eval:frontier}).

Modelled robot time uses cell-calibrated costs of 1\,s per 100\,mm rolled, 1\,s per line turn, 15\,s for region positioning and 100\,s per unload--scan--reload cycle, excluding the initial flat scan. Decision time, measured on the cell's computing setup, includes recipe generation, candidate selection, and simulator predictions for closed-loop execution. Each closed-loop decision takes 48\,s. Time per successful part divides the total robot and decision time of all 225 runs, including failures, by the number of successes. Confidence intervals use a paired bootstrap over targets, keeping each target's three response settings together; for the open-loop evaluation of Section~\ref{sec:eval:planner}, the bootstrap resamples test trajectories, keeping all tasks of a trajectory together.
\subsection{Closed-Loop Performance in Simulation}

At the calibrated response, our planner with outcome estimation
succeeds on 50 of 75 targets, compared with 37 for the
frontier-model baseline (Table~\ref{tab:main}). All open-loop
methods degrade as the response increases, primarily through
overforming. At $g=1.4$, \textbf{all 75 recipes selected by our outcome
estimator overform, yet 56 retain high pattern correlation}
($\rho\ge0.99$), suggesting that their spatial plans remain useful.
This supports our hypothesis that where to form remains
valid, while how much to form must be adapted.

\begin{figure}[t]
  \centering
  \includegraphics[width=0.62\linewidth]{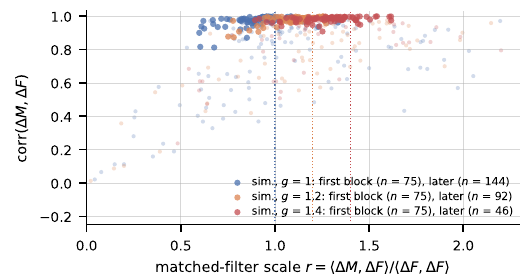}
  \caption{\textbf{Where to form transfers across responses.} For every executed block of the closed-loop test runs, the correlation between the measured height-field change $\Delta M$ and the simulator's predicted change $\Delta F$ over the same passes, against the response observation $r$ of Section~\ref{sec:dose}. Large points: first blocks; small points: later blocks; dotted lines: the true response multiplier.}
  \label{fig:transfer}
\end{figure}

Figure~\ref{fig:transfer} tests this hypothesis at the level of individual blocks. For first blocks, the measured change correlates with the predicted change at a median of 0.98 at every $g$, while the response observation $r$ has medians of 0.92, 1.13 and 1.29 at $g=1.0$, 1.2 and 1.4: the simulator predicts the shape of the change, and the response multiplier captures its size. Later, smaller changes correlate at a median of 0.85, which is why the response belief weights observations by their predicted magnitude.

At $g=1.2$ and $1.4$, \textbf{all closed-loop methods achieve more successes and less
overforming than the open-loop baselines}.
At $g=1$, open-loop execution with outcome estimation yields
slightly more successes than our closed-loop system
(50 versus 47), but more overformed sheets (6 versus 1).
Here, execution matches the calibrated
response assumed during planning, which leaves less scope for
feedback.
Across all 225 runs, online adaptation also comes at a cost. It leaves more sheets
underformed, and the time per successful part roughly doubles
(1579\,s versus 810\,s).

Across 225 runs, the RL execution policy achieves the most
successes, fewest overformed sheets and lowest time per
successful part among closed-loop methods. Compared with
the greedy policy under the same shield, it yields 10 more successes
(95\% CI $[2,18]$), with observed reductions of 5 overformed
sheets and about 160\,s per successful part.

\begin{table}[t]
  \caption{Risk limit $\delta$. The greedy policy and the RL execution policy, each re-run or retrained at $\delta\in\{0.05,0.1,0.2\}$ and pooled over 225 runs, and the paired differences RL minus greedy with 95\% CIs.}
  \label{tab:delta}
  \centering\small
  \setlength{\tabcolsep}{4.5pt}
  \begin{tabular}{@{}lrrrrrrrrr@{\,}lr@{\,}l@{}}
    \toprule
    & \multicolumn{4}{c}{Greedy policy} & \multicolumn{4}{c}{RL execution policy} & \multicolumn{2}{c}{$\Delta$ Succ.} & \multicolumn{2}{c}{$\Delta$ Over} \\
    \cmidrule(lr){2-5}\cmidrule(lr){6-9}
    $\delta$ & Succ. & Over & Under & Patt. & Succ. & Over & Under & Patt. & & & & \\
    \midrule
    0.05 & 65 & 20 & 103 & 37 & 68 & 19 & 102 & 36 & $+3$ & $[-7,13]$ & $-1$ & $[-7,5]$ \\
    0.1 & 78 & 29 & 76 & 42 & 88 & 24 & 71 & 42 & $+10$ & $[2,18]$ & $-5$ & $[-12,1]$ \\
    0.2 & 94 & 51 & 36 & 44 & 92 & 37 & 45 & 51 & $-2$ & $[-12,9]$ & $-14$ & $[-23,-5]$ \\
    \bottomrule
  \end{tabular}
\end{table}

The risk limit sets the trade-off between successes and overforming for both policies (Table~\ref{tab:delta}). Tightening it to $\delta=0.05$ leaves about a hundred sheets underformed, and loosening it to $0.2$ overforms 51 sheets under the greedy policy but 37 under the RL policy. At every $\delta$ the RL policy overforms no more sheets than the greedy policy, and it matches or exceeds its success count at the two lower limits; at $\delta=0.2$ the two policies differ by two successes (not significant) while the RL policy's reduction in overforming is significant.

\begin{figure*}[t]
  \centering
  \includegraphics[width=\textwidth]{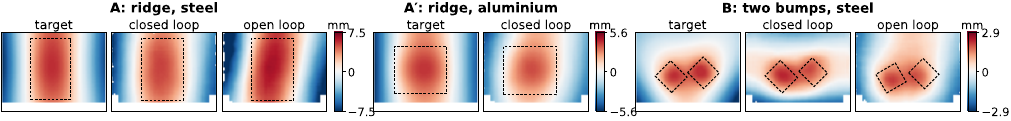}
  \caption{\textbf{Physical forming results} for Demos A, A$'$ and B. Target shapes and denoised height maps from physical scans after closed- and open-loop execution. Dashed boxes mark the rolling regions (reference regions on the targets, executed regions on the formed sheets). Colour scales are in mm.}
  \label{fig:real}
\end{figure*}

\subsection{Component and Training Ablations}
\begin{table}[t]
  \caption{Ablations over 225 runs: changes from our full system
  (88 successes, 24 overformed), with 95\% confidence intervals.}
  \label{tab:paired}
  \centering\footnotesize
  \setlength{\tabcolsep}{3pt}
  \begin{tabular}{@{}lr@{\,}lr@{\,}l@{}}
    \toprule
    Modification
    & \multicolumn{2}{c}{$\Delta$ Success $\uparrow$}
    & \multicolumn{2}{c}{$\Delta$ Overformed $\downarrow$} \\
    \midrule
    Remove scan estimator
    & $-61$ & $[-76,-46]$ & $-22$ & $[-32,-13]$ \\
    Remove amplitude belief
    & $+3$ & $[-9,15]$ & $+30$ & $[20,41]$ \\
    Disable response updates
    & $-7$ & $[-14,0]$ & $+8$ & $[1,15]$ \\
    Remove outcome estimator
    & $-7$ & $[-20,7]$ & $+2$ & $[-7,11]$ \\
    \midrule
    Remove shield throughout
    & $-5$ & $[-16,7]$ & $+13$ & $[6,21]$ \\
    Shield at runtime only
    & $-5$ & $[-14,4]$ & $+8$ & $[2,14]$ \\
    Remove greedy initialisation
    & $-4$ & $[-11,3]$ & $-1$ & $[-6,3]$ \\
    \bottomrule
  \end{tabular}
\end{table}

For the component ablations (Table~\ref{tab:paired}, top),
we disable each component without retraining the execution policy.
The bottom rows compare alternative training settings. \textbf{The scan estimator supports target attainment, while the
amplitude belief and response updates help limit overforming}
(Table~\ref{tab:paired}). Without scan correction, biased
readings trigger premature stopping, leaving 178 of 225 runs
underformed.
Training with the shield improves overforming control, while initialisation from the greedy
policy shows no clear benefit.

\subsection{Comparison with Closed-Source Foundation Models}
\label{sec:eval:frontier}

\begin{table*}[t]
  \caption{Planning from flat sheets on the 75 test targets, one recipe per target executed in the simulator without feedback. Closed-source models receive 0, 5 or 20 solved examples in context and one retry if the recipe cannot be parsed or executed; our planner is evaluated with a single attempt.}
  \label{tab:frontier}
  \centering\footnotesize
  \begin{threeparttable}
  \setlength{\tabcolsep}{3pt}
  \begin{tabular}{@{}llcccccc@{}}
    \toprule
    Planner & Examples & Succ. & Under/Over/Patt./Inv. & Centre / size (mm) & Latency (s) & Cost (\$) & Won / lost \\
    \midrule
    GPT-6 Astra & 0 & 1 & 74/0/0/0 & 7.2 / 20.9 & 144 & 0.25 & -- \\
     & 5 & 29 & 17/18/11/0 & 4.8 / 16.4 & 152 & 0.31 & -- \\
     & 20 & 37 & 18/9/11/0 & 4.6 / 12.0 & 148 & 0.39 & 18 / 17 \\
    Gemini 4 Argon & 0 & 4 & 64/3/4/0 & 9.6 / 19.8 & 81 & 0.08 & -- \\
     & 5 & 21 & 17/27/10/0 & 8.4 / 14.8 & 39 & 0.06 & -- \\
     & 20 & 24 & 13/24/14/0 & 7.2 / 13.3 & 26 & 0.12 & 9 / 21 \\
    Claude Fable 5.1 & 0 & 0 & 68/3/4/0 & 9.3 / 27.2 & 199 & 0.79 & -- \\
     & 5 & 14 & 18/35/8/0 & 8.7 / 19.2 & 24 & 0.20 & -- \\
     & 20 & 17 & 22/22/14/0 & 8.8 / 14.7 & 20 & 0.23 & 6 / 25 \\
    \midrule
    Our planner, single recipe & -- & 36 & 21/12/5/1 & 2.0 / 6.2 & 12 & -- & -- \\
    Our planner + outcome est. & -- & \textbf{50} & 15/6/4/0 & 2.0 / 8.0 & 15 & -- & 24 / 10 \\
    \bottomrule
  \end{tabular}
  \begin{tablenotes}\footnotesize
    \item[] Under/Over/Patt./Inv.: underformed, overformed, pattern mismatch, invalid recipe. Centre / size: median per-target errors (mm) of the working regions against the reference recipe. Latency: median per recipe. Cost: recorded API price per target, including retries. Won / lost: targets on which the row and our single-recipe planner differ in success.
  \end{tablenotes}
  \end{threeparttable}
\end{table*}

Table~\ref{tab:frontier} compares our planner with the three closed-source frontier models of Section~\ref{sec:protocol} on the 75 test targets, all with the same input format. Without examples, the closed-source models succeed on 0--4 targets and underform 64--74, although they place region centres within 7--10\,mm of the reference: they identify where to form but not how much. In-context examples mainly correct the amount. With 20 examples, GPT-6 Astra succeeds on 37 targets, one more than our single-recipe planner (won 18, lost 17 on the targets where they differ); Gemini 4 Argon and Claude Fable 5.1 succeed on 24 and 17. Selection by the outcome estimator raises our planner to 50 successes, 13 more than Astra (95\% CI $[3,23]$), at a tenth of its latency and with region centres within 2\,mm of the reference against 4.6--8.8\,mm. The same recipes executed at $g=1.2$ and $1.4$ (Section~\ref{sec:protocol}) overform 60--64 and 70--75 of the 75 sheets for all three models, so the degradation of open-loop execution under response mismatch in Table~\ref{tab:main} does not depend on which planner produced the recipe. These comparisons evaluate complete configurations rather than isolating model architecture: our planner is fine-tuned on 6,239 examples and selects among eight candidates, whereas the closed-source models receive at most 20 in-context examples and generate one recipe per task.

\subsection{The Planner in Isolation}
\label{sec:eval:planner}

\begin{table}[t]
  \caption{The planner without feedback on 534 flat-start and 74 intermediate-start test tasks, each recipe executed once in the simulator.}
  \label{tab:planner-iso}
  \centering\small
  \begin{threeparttable}
  \setlength{\tabcolsep}{4pt}
  \begin{tabular}{@{}lccrrrr@{}}
    \toprule
    Decoding & Flat starts & Interm. & Under & Over & Patt. & Time (s) \\
    \midrule
    Single recipe (greedy) & 262 (49\%) & 55 & 132 & 108 & 28 & 115 \\
    Outcome est., best of 8 & \textbf{360 (67\%)} & 57 & 88 & \textbf{38} & 48 & 116 \\
    Oracle, best of 8 & 449 (84\%) & 65 & 26 & 16 & 43 & 111 \\
    Retrieval & 269 (50\%) & -- & 129 & 43 & 93 & -- \\
    Trained on clean fields, greedy & 219 (41\%) & 45 & 156 & 121 & 33 & 122 \\
    \bottomrule
  \end{tabular}
  \begin{tablenotes}\footnotesize
    \item[] Under/Over/Patt. and Time (median modelled execution time of the recipe) refer to the flat starts; the remaining flat starts are invalid recipes.
  \end{tablenotes}
  \end{threeparttable}
\end{table}

The closed loop depends on the planner proposing usable regions from any intermediate state. To test this without the execution policy, we extract from the 75 test trajectories every pair of a flat sheet and a later state (534 flat-start tasks) and one intermediate state per trajectory paired with its final shape (74 intermediate-start tasks), and execute each recipe once in the simulator at the calibrated response (Table~\ref{tab:planner-iso}). Greedy decoding succeeds on 262 flat starts and 55 intermediate starts. Of the 240 flat-start failures outside the amplitude tolerance, 190 still satisfy $\rho\ge0.99$, supporting the need to adapt forming amounts even when the resulting shape pattern matches the target. Selection by the outcome estimator raises flat-start success to 360 (+18 points, 95\% CI $[12,25]$) and cuts the irreversible overformed outcomes from 108 to 38 without lengthening the recipes; the gain is not significant for the tilted ridges of D3, the two-to-four-region targets of D4 or the intermediate starts. It comes from selection rather than sampling: on the 503 flat starts where all eight samples are executable, a random sample succeeds 45\% of the time, the estimator's pick 69\% and the oracle, the best of the same eight samples by executed outcome, 84\%.

As a learning-free reference, retrieval executes the recorded recipe of the training target whose height field is most similar to the test target. It succeeds on 269 flat starts, as often as greedy decoding but 17 points below selection by the outcome estimator (95\% CI $[8,26]$), and its successes concentrate on near copies of training targets: 174 in the nearest third of the flat starts, ranked by target similarity to the training set, against 3 in the farthest third, where the fine-tuned planner with selection succeeds on 87. This retrieval baseline, which replays whole recorded recipes, does not apply to intermediate states, from which every replan in the closed loop starts. Finally, training on scan-like inputs matters: the same model fine-tuned on clean simulated fields succeeds on 219 scan-like flat starts against 262.

\subsection{Physical Experiments}
\label{sec:eval:real}

We deploy the simulation-tested system unchanged on the robotic cell, testing five sheets. Steel experiments compare open- and closed-loop execution for a single ridge (Demo A) and two bumps in oppositely tilted regions (Demo B). An additional ridge tests closed-loop adaptation to uncalibrated aluminium (Demo A$'$). Open-loop runs omit intermediate scans. Initial recipes are shared in A and independently sampled in B. Final metrics average three scans. To assess local bump placement and shape in B, we subtract a fitted quadratic bend (79\% of the target variance) before computing local metrics.

\begin{table}[t]
  \caption{Physical runs: passes executed, scans after the flat scan, and the final readings (mean of three scans) from the scan estimator and from the cleaned span alone. For Demo B, $\rho$ is the local bump correlation after bend removal; the whole-field $\rho$ of the other sheets is shown. The five flat sheets of these runs read 0.17--0.47 from the cleaned span and 0.02--0.11 from the estimator.}
  \label{tab:real-sheets}
  \centering\small
  \setlength{\tabcolsep}{5pt}
  \begin{tabular}{@{}llcccccc@{}}
    \toprule
    Demo & Sheet, execution & Passes & Scans & $\ahat$ & $\rho$ & $\ahat$, cleaned span \\
    \midrule
    A & steel, closed loop & 3 & 3 & 0.94 & 0.99 & $0.97\pm0.01$ \\
    A & steel, open loop & 3 & 0 & 1.29 & 0.96 & $1.41\pm0.03$ \\
    A$'$ & aluminium, closed loop & 3 & 1 & 0.86 & 0.98 & $0.86\pm0.01$ \\
    B & steel, closed loop & 16 & 6 & 0.93 & 0.88 & $1.02\pm0.08$ \\
    B & steel, open loop & 10 & 0 & 0.87 & 0.75 & $1.05\pm0.06$ \\
    \bottomrule
  \end{tabular}
\end{table}

Table~\ref{tab:real-sheets} lists the per-sheet records, including the reading of the cleaned span alone, which lies above the estimator's on every steel sheet. In Demo A, the three closed-loop blocks use 30, 21 and 12 lines, i.e., the execution policy thins the passes as the amplitude belief approaches the tolerance.

\begin{figure}[htb]
  \centering
  \includegraphics[width=0.72\linewidth]{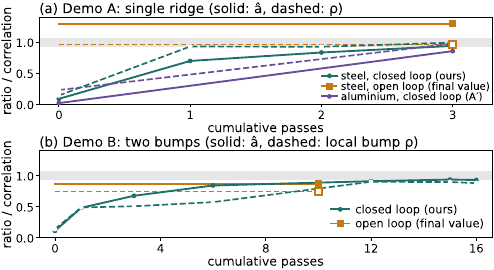}
  \caption{\textbf{Physical forming progress.}
Solid lines show the amplitude ratio $\ahat$ and dashed lines the pattern correlation $\rho$ (local bump correlation in (b)).
Closed-loop curves connect the scans.
Open-loop runs are scanned only at the end (squares), so horizontal lines show their final values.
Grey bands mark the amplitude tolerance.}
  \label{fig:process}
\end{figure}

In Demo A, \textbf{closed-loop execution keeps the sheet within
tolerance, while open loop overforms the sheet}. The closed-loop
run reaches an amplitude
ratio of 0.94 with $\rho=0.99$ in three passes before the risk test
stops further rolling, using 30\% fewer rolling lines than
open loop (63 versus 90). The same initial recipe executed open loop reaches
1.29, compared with the predicted 0.98
(Figures~\ref{fig:real} and~\ref{fig:process}).

In Demo B, closed-loop execution autonomously switches
between regions with the correct $\pm45^\circ$ tilts,
placing both region centres within 1.5\,mm of their references.
At the 16-pass budget, its amplitude ratio is 0.93, just within tolerance, versus
0.87 (underformed) for open loop. After bend removal, local
bump-peak position errors before alignment are 7\,mm versus 11\,mm, with higher closed-loop local correlation
(Figure~\ref{fig:process}b).

In Demo A$'$, the first block executes three of six planned
passes and raises the response estimate from 0.98 to 1.27
(1.05--1.15 in closed-loop Demo A), consistent with aluminium's stronger
response under the tested conditions. The next-step risk
test stops execution at an amplitude ratio of 0.86,
conservatively leaving the sheet underformed. These physical
results are preliminary, with one sheet per condition.

%% file: sections/07_discussion.tex
\section{Conclusion and Future Work}
\label{sec:discussion}

We presented \sys{}, which automates English-wheel forming by
planning where to form with a simulation-trained VLM and
adapting how much to form on each sheet online. In simulation, online adaptation improves
target attainment and reduces overforming under response
mismatch, and the RL execution policy overforms no more sheets than the greedy policy at every risk limit tested. Without feedback, the fine-tuned planner with outcome-estimator selection outperforms closed-source foundation models given solved examples in context and a retrieval baseline, performs better than retrieval on the test targets least similar to the training set, and plans from intermediate states. Preliminary physical trials show amplitude control
within tolerance and autonomous region switching.

Our results also have limitations. In Demo B, the
right bump reaches only 60\% of its target height after 16
passes, and we have not verified that the
simulation-generated target is physically achievable. The simulation results use one training seed, and the closed-loop comparison does not yet include replanning-only execution or a multi-step MPC baseline.
Future work will
(1) expand physical trials across sheets, thicknesses and shapes,
(2) test weaker responses ($g<1$),
(3) compare with replanning-only execution and a multi-step MPC baseline,
(4) evaluate robustness across training seeds,
and (5) compare with an experienced operator.